\documentclass[sigconf,nonacm]{acmart}
\usepackage{graphicx}
\usepackage{tabularx}
\usepackage{caption}
\usepackage{enumitem}
\usepackage[table]{xcolor}
\usepackage{tikz}
\usepackage{pifont}
\usepackage{booktabs}
\usepackage{soul}
\usepackage{multirow}
\newif\ifhavetodonotes
\IfFileExists{todonotes.sty}{\havetodonotestrue}{\havetodonotesfalse}
\ifhavetodonotes
  \usepackage{todonotes}
\else

\fi

\usetikzlibrary{positioning,shapes.geometric,calc,fit,backgrounds,arrows,decorations.pathreplacing}

\usepackage{xspace}
\newcommand{\ourChap}{SHARP\xspace}

\AtBeginDocument{%
  }

\makeatletter
\renewcommand\noindentparagraph{\def\@toclevel{4}%
  \@startsection{paragraph}{4}{\z@}%
  {-1sp}%
  {-3.5\p@}%
  {\ACM@NRadjust{\bfseries}}}
\makeatother

\begin{document}

\title{SHARP: Structured Hierarchical Agentic Reasoning for\\Corporate Bond Pricing}

\author{Ni Ma}
\email{nma55@bloomberg.net}
\affiliation{%
  \institution{Bloomberg}
  \city{New York}
  \state{NY}
  \country{USA}}

\author{Chen-Tse Tsai}
\email{ctsai54@bloomberg.net}
\affiliation{%
  \institution{Bloomberg}
  \city{New York}
  \state{NY}
  \country{USA}}

\author{Yeu-Chern Harn}
\affiliation{%
  \institution{Bloomberg}
  \city{New York}
  \state{NY}
  \country{USA}}

\author{Chirag Gupta}
\email{cgupta61@bloomberg.net}
\affiliation{%
  \institution{Bloomberg}
  \city{New York}
  \state{NY}
  \country{USA}}

\author{Prabhanjan Kambadur}
\affiliation{%
  \institution{Bloomberg}
  \city{New York}
  \state{NY}
  \country{USA}}

\author{Ioana Baldini}
\email{ibaldinisoar@bloomberg.net}
\affiliation{%
  \institution{Bloomberg}
  \city{New York}
  \state{NY}
  \country{USA}}

\author{David Rosenberg}
\affiliation{%
  \institution{Bloomberg}
  \city{Toronto}
  \state{ON}
  \country{Canada}}

\author{Camilo Ortiz}
\affiliation{%
  \institution{Bloomberg}
  \city{New York}
  \state{NY}
  \country{USA}}

\renewcommand{\shortauthors}{Ma et al.}

\begin{abstract}
Corporate bond pricing is challenging due to wide variations in
bond liquidity and high sensitivity to market volatility.
We introduce a multi-agent LLM pipeline, \ourChap{}, that adapts to a
bond's liquidity and the prevailing market volatility in two ways:
\emph{spatially}, it routes through a hierarchy of pricing agents which look at trades from bonds in progressively broader cohorts, stopping when an agent's elicited confidence crosses a threshold;
\emph{temporally}, each agent selects its lookback window and time-decay profile
based on trade density and market conditions.
Each \ourChap agent has the following features: a structured chain-of-thought (CoT) schema that forces it to declare numerical intermediates before committing to a final prediction, joint yield-spread predictions that provide a complementary reasoning signal, and inputs of past prediction errors that are used for online calibration. 
We evaluate \ourChap{} on TRACE corporate bond trades from February to May 2026---all beyond
the training cutoffs of LLMs that we use. \ourChap{} generally outperforms
LightGBM, Chronos-2, a single-agent CoT-LLM, and Last Trade across liquidity tiers and market regimes.
Relative to Chronos-2 and the same-backbone CoT-LLM, the largest improvements occur for the least-liquid bonds; relative to LightGBM, the improvement is larger in the volatile period; and relative to Last Trade, \ourChap{} has higher prediction coverage, especially for the least-liquid bonds.
In addition to improved predictive accuracy and coverage, \ourChap produces a trace of
structured evidence, intermediate calculations, adjustments, and rationales
underlying each prediction, enabling systematic analysis of the pricing process.
\end{abstract}

\ccsdesc[500]{Computing methodologies~Multi-agent systems}
\ccsdesc[500]{Applied computing~Forecasting}

\keywords{corporate bond pricing, intraday nowcasting, illiquid bonds, multi-agent systems, large language models, structured chain-of-thought}

\maketitle

\section{Introduction}
\label{sec:introduction}
The US corporate bond market comprises over 30,000 active securities with \$11.7
trillion outstanding in debt~\cite{sifma2026corpbonds}.
These bonds span a wide range of liquidity~\cite{bao2011illiquidity,
goldstein2007liquidity}: 57\% have less than $\$1M$ in monthly volume (TRACE
~\cite{finra2002trace}, May 2026), amounting to only a handful of trades.
Market volatility compounds this challenge: calm periods can give way to acute
dislocations (e.g., the 2026 Iran/oil crisis) during which historical pricing
relationships break down rapidly.
Institutions need accurate bond pricing for the full range of liquidity and
volatility, through the day, for accurate trade execution and risk management.

We study intraday \emph{nowcasting} of bond prices:
given a target bond, a query time, and a reporting-party side,\footnote{We
anchor `trade side' to the market-maker or the bond dealer. For example, a buy trade
refers to dealer-buy.} we predict the \emph{yield} at which that bond would
trade using \emph{direct observations} (DirectObs), the target bond's own past
trades; and \emph{observed comparables} (ObsComp), past trades from other bonds.

\begin{figure*}[t]
\centering
\resizebox{\textwidth}{!}{\input{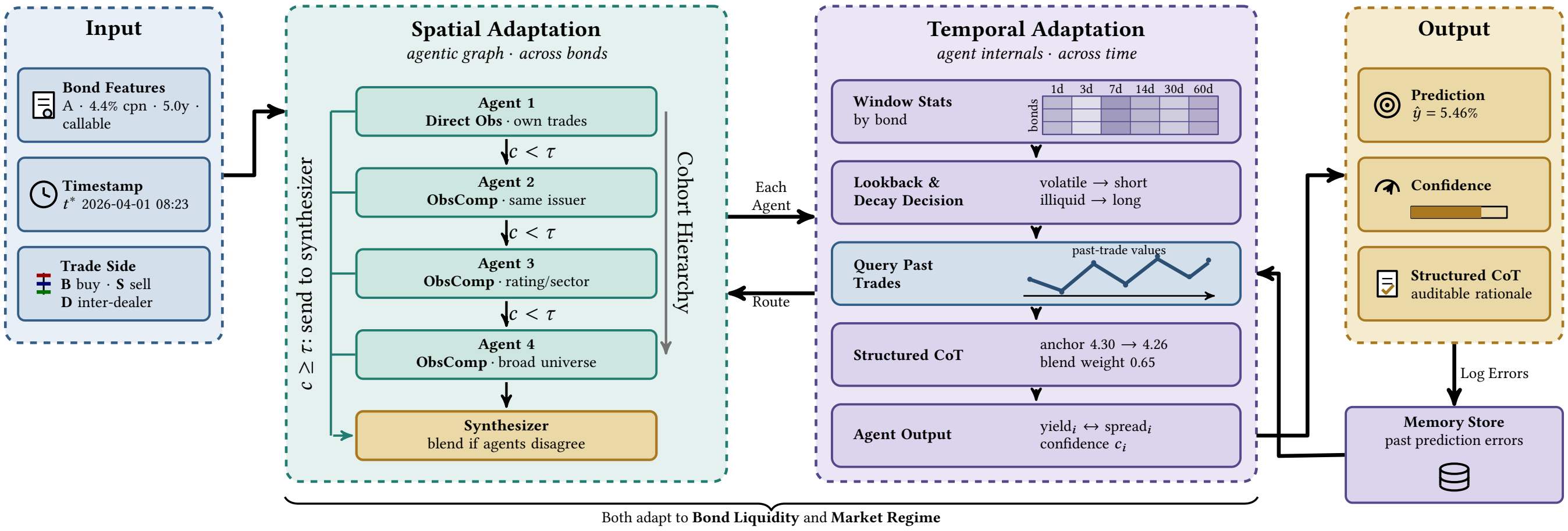}}
\caption{\normalfont
\ourChap estimates the target bond's yield using four agents that reason within
successively broader bond cohorts. Agent routing is determined by confidence $c$
produced by previous agents: if a confidence threshold $\tau$ is not crossed, a
higher agent is called (the higher the agent's number, the broader the bond cohort
it uses). Each agent selects the lookback window and time-decay profile and uses
a structured CoT to reason about the prediction. 
A memory store injects past prediction errors to aid online calibration. The
last executed pricing agent provides the final output unless the agents disagree
broadly, in which case a synthesizer produces the final blended estimate.
}
  \label{fig:framework}
\end{figure*}
Specifically, we investigate the utility of agentic approaches to bond
nowcasting and treat bond pricing as an adaptive reasoning task: input
selection, regime adaptation, and structured numerical reasoning are all central
to accuracy.
We introduce \ourChap, a multi-agent LLM pipeline (Figure~\ref{fig:framework})
that adapts to the following challenges in bond pricing.
First, trades arrive at \emph{irregular intervals}, which makes it hard to
decide a priori which evidence to incorporate for a particular prediction.
Through tool-enabled LLMs, \ourChap decides how far back to look and adapts
which data to retrieve for each individual bond prediction.
Second, many bonds are illiquid and have stale direct observations, and accurate
pricing requires \emph{cross-bond spatio-temporal reasoning}--borrowing
information from comparable bonds while accounting for differences in maturity,
coupon, callability, credit quality, and the timing of the observed
comparable trade.
\ourChap implements this spatio-temporal reasoning through four agents that
progressively expand from the target bond's own trades to broader cohorts of
comparable bonds.
Each agent refines the preceding agent's price estimate, while pricing
confidence and trade availability determine how far the reasoning chain
proceeds.

To reduce the likelihood of hallucinations, each agent outputs a structured
chain-of-thought (CoT) with numerical intermediate fields~\cite{anthropic2025structuredoutputs} and reasoning
underlying each prediction, enabling systematic analysis of the pricing process.
To learn from previous errors, \ourChap uses online error correction: when an
agent retrieves supporting trades, past prediction errors on those trades, if
available, are injected into its context, allowing the agent to identify recent
biases and apply post-correction adjustments.

We evaluate \ourChap on TRACE corporate bond trades from February to May 2026:
this is both after the evaluated LLMs’ training cutoffs and spans calm and
volatile market regimes.
Using Claude Opus 4.6~\cite{anthropic2025claude} and
GPT-5.5~\cite{openai2025gpt}, we compare against four baselines—Last Trade (the
most recent same-side eligible-sized trade), LightGBM
(gradient-boosted decision trees), Chronos-2~\cite{ansari2025chronos2} (a
state-of-the-art time series foundation model), and a CoT LLM.
\ourChap beats the baselines across most periods and liquidity tiers.

\section{Problem Formulation}
\label{sec:problem-formulation}

We formulate corporate bond pricing as a yield nowcasting task: given a target
bond, a query time, and a reporting-party side, we
predict the \emph{yield} at which the bond would transact. We use yield to worst (YTW) because many corporate bonds contain embedded call or other redemption provisions; YTW is the minimum yield across maturity and applicable redemption scenarios. For each trade, we use spread to benchmark defined as YTW minus the corresponding point-in-time Treasury benchmark yield. Throughout the paper, \emph{yield} denotes YTW and \emph{spread} denotes spread to benchmark.

For each historical trade, models have access to its execution time, TRACE reporting time,
trade size, reporting-party side, reported yield and spread, and point-in-time bond characteristics such as credit rating, maturity, coupon, sector,
callability, and subordination.
Only trades whose TRACE reporting times precede the query time are made
available, ensuring that all predictions use only the information
that would have been available in real time.
In addition to historical trades, \ourChap receives the query time,
the target bond's point-in-time characteristics, and the
reporting-party side. The query does not include a notional-size
input, although historical trade sizes remain available as context
for assessing the relevance of past observations.
For each query, \ourChap outputs a yield prediction and a structured CoT.
Section~\ref{sec:framework} describes how \ourChap adaptively selects and
combines sources of evidence.
\section{The \ourChap{} Pipeline}\label{sec:framework}

\ourChap{} is implemented as a pipeline of four tool-using LLM
pricing agents and a separate rule-based synthesizer, linked by confidence-based
routing (Figure~\ref{fig:framework}).
Each prediction proceeds through up to three stages: direct-observation pricing,
comparable-bond pricing, and synthesis.
\ourChap{} first prices the target bond using its own historical trades, then widens to
progressively broader comparable bond cohorts, with each agent refining the previous estimate.
If the executed agents' estimates still disagree substantially after blending, the synthesizer reconciles
their estimates.

\ourChap{} adapts along two axes. \emph{Spatial adaptation} widens
the evidence cohort while pricing confidence is low and additional
trades remain.
\emph{Temporal adaptation} lets each agent select
a lookback window and time-decay profile, retrieve supporting
trades, and produce a structured CoT.
Both adaptations respond to bond liquidity and market regime. A memory store providing past
prediction errors aids calibration, and \ourChap{} may reason in both the
yield and spread domains.

\subsection{Cohort Hierarchy, Routing, and Retrieval}\label{sec:routing}

\noindentparagraph{Cohort Hierarchy.}
Agents are organized into a hierarchy of progressively broader evidence cohorts. As cohort breadth increases, the available evidence becomes more abundant and often more recent, but less comparable to the target bond. Conversely, narrower cohorts contain fewer historical trades but provide evidence that is directly relevant to the target bond.
Agent~1 uses the target bond's own historical trades; Agent~2 adds same-issuer peers with
tight bond attribute matching; Agent~3 broadens to issuers with the same rating and
sector; and Agent~4 uses the broad universe under relaxed matching constraints.
Illiquid bonds and regime shifts may require broader cohorts, whereas liquid
bonds in stable markets can often be priced from direct observations alone.

\noindentparagraph{Confidence-Based Routing.}
Each agent produces an estimate and a confidence score \(c\) on a 0-10 scale. Section~\ref{sec:adaptation} presents an analysis of the confidence scores.
If \(c \geq \tau\) (the confidence threshold), or no broader evidence remains, routing stops. Otherwise, the controller invokes the next broader agent whose cohort adds
trades, skipping agents that add no new evidence. 
The last executed agent's estimate is the default prediction; optional synthesis
is described in Section~\ref{sec:arch_refine}.

\noindentparagraph{Retrieving Trade Evidence.}
Before retrieval, each agent receives summary statistics--trade count and the
minimum, maximum, mean, and median of yield, spread, and historical notional
size--over its candidate evidence pool for a fixed set of lookback windows
\{1, 3, 7, 14, 30, 60\} days.
Agent~1's statistics cover the target bond's own trades; those for Agents~2--4
cover the relevant cohort and are also broken down by bond.
Each agent is instructed to select a lookback window and
time-decay profile 
based on trade density and market regime and then call a
tool to retrieve the corresponding trades.

\subsection{Direct-Observation Pricing (Agent~1)}\label{sec:agent1}
Agent~1 estimates the target bond's transaction yield from the bond's prior trades (DirectObs).
It retrieves trades over its selected lookback window, weighs them by recency,
historical notional size, and reporting-party side, and outputs a structured CoT
with paired yield and spread estimates and confidence scores on a 0--10 scale.

In addition to trade retrieval instructions, Agent~1's prompt provides \emph{domain knowledge} for reasoning over a bond's own trades and instructions to produce a \emph{structured output} following a predefined schema with validation rules for intermediate values. For example, Agent~1 is instructed to give greater weight to institutional trades than to small
retail lots, to apply its selected exponential time-decay profile, and to account
for bid--ask offsets by adjusting buy, sell, and inter-dealer observations to
the target reporting-party side before comparison. The structured output comprises the selected window, key evidence statistics, a regime assessment before producing yield and spread estimates, and prediction confidence. Validation instructions require the reported statistics to be derivable from the retrieved
trades and the estimate to lie within the observed range of the selected domain,
unless any departure is justified. 

As an example, Table~\ref{tab:agent1_example} reports only the fields needed to understand the illustrated decision (the generated output contains additional statistics, omitted for brevity). In this regime-shift example, Agent~1 anchors to a recent institutional matching-side trade and predicts a yield of 5.4128\% and a spread of 189.22 bps with confidence 9.

\begin{table}[t]
\centering
\footnotesize
\caption{\normalfont Selected decision-relevant fields from an Agent 1 output for a regime-shift case.}
\label{tab:agent1_example}
\begin{tabularx}{\columnwidth}{@{}l X@{}}
\toprule
Field & Selected output \\
\midrule
Window and evidence & 7 days; 39 trades, including 22 institutional and 10 matching-side trades \\
Key levels & Anchor trade: 5.4128\% yield / 189.22 bps spread; matching-side mean yield: 5.4363\% \\
Regime & Shift: yields fell from approximately 5.44–5.49\% to 5.35–5.38\%, then rebounded \\
Decision & Anchor to the recent 1MM institutional matching-side trade, 21 minutes before the query \\
Output & 5.4128\% yield; 189.22 bps spread; confidence 9/10 \\
\bottomrule
\end{tabularx}
\end{table}

\subsection{Comparable-Bond Pricing (Agents~2--4)}\label{sec:agents234}

Agents~2--4 use the same-issuer, same-rating/sector, and broad-universe comparable
cohorts, respectively.  Each agent derives a comparable-based estimate and blends it with the previous
agent's estimate. As with Agent~1, the prompt for ObsComp agents includes both \emph{domain knowledge} and \emph{structured output} instructions. For example, Agents 2–4 are instructed to use comparable trades as anchors and to explicitly adjust them for differences in issuer or credit, maturity, callability, coupon, liquidity, and reporting-party side. The adjustment values are generated by the agent rather than hard-coded, while the structured output records each nonzero adjustment and its rationale.

Before producing its final estimate, a comparable agent outputs several fields according to a schema that is provided in its prompt. The generated fields include the selected anchor, explicit nonzero adjustments, blend weight, previous estimate, and final prediction and confidence. For example,
Table~\ref{tab:comps_example} shows that the selected comparable is adjusted from 233.78 to 222.78 bps, blended with the previous 234.56 bps estimate to obtain 226.90 bps, and then corrected by \(-3\) bps, yielding a final estimate of 223.9 bps. Additional evidence summaries and rationale fields are omitted for brevity.

\begin{table}[t]
\centering
\footnotesize
\caption{\normalfont Selected fields from an Agent~4 output showing comparable adjustment, blending, and online correction. Only nonzero adjustments are shown.}
\label{tab:comps_example}
\begin{tabularx}{\columnwidth}{@{}l X@{}}
\toprule
Step & Value \\
\midrule
Previous estimate & 234.56 bps (confidence 5) \\
Comparable anchor & YKBNK 7.25\% 2030 at 233.78 bps \\
Adjusted comparable & \(233.78 - 7.00 - 4.00 = 222.78\) bps (maturity and reporting-side adjustments) \\
Blend & \(0.65(222.78) + 0.35(234.56) = 226.90\) bps \\
Online correction & \(-3.00\) bps, based on a recent overprediction for another Turkish bank (VAKBN) \\
Final output & 223.9 bps (confidence 6) \\
\bottomrule
\end{tabularx}
\end{table}

\subsection{Architectural Refinements}\label{sec:arch_refine}
\noindentparagraph{Synthesizer.}
As the pricing pipeline progresses, each agent refines the aggregate estimate produced thus far. Consequently, \ourChap uses the prediction of the final executed agent as its default output. The synthesizer is activated when the difference between the highest and lowest agent estimates exceeds a fixed threshold relative to their midpoint. The synthesizer starts from the earliest estimate and successively incorporates later estimates according to confidence-weighted blending, while constraining the weights to prevent any single agent from either dominating the final prediction or being disregarded.

\noindentparagraph{Online Error Correction.}
\ourChap supports online self-calibration by maintaining a memory of past prediction errors. For each prediction, the errors associated with the retrieved supporting trades are injected into the agent's context. Using these historical errors,\footnote{All errors injected into the context precede the prediction time, and no forward-looking information is leaked.} the agent may apply a basis-point post-correction and record the rationale for the adjustment in the structured CoT. Agent~1 uses recent errors from the target bond, while Agents~2--4 may additionally leverage errors from similar bonds in their selected cohorts. Such an adjustment example is showcased in Table~\ref{tab:comps_example}, where an overprediction on another
Turkish bank bond leads to a conservative \(-3\)-bps correction, moving the
estimate from approximately \(227\) bps to a final estimate of \(223.9\) bps.

\noindentparagraph{Multi-Domain Reasoning.}
\label{sec:multi-domain}

The first pricing agent predicts both yield and spread, each with a confidence score. \ourChap{} selects the prediction domain using a confidence-based rule (defaulting to spread unless yield is substantially more confident), after which all subsequent agents operate in the selected domain. The larger of the two initial confidence scores is used for routing. 
Joint elicitation encourages the LLM to reason over two related pricing representations of the bond trade and proved empirically more accurate in our development experiments than requesting either of the estimates. When spread is selected, it is converted to yield for evaluation by adding the target bond’s point-in-time Treasury benchmark yield.

\section{Experimental Setup}\label{sec:setup}

\subsection{Data and Temporal Splits}

We conduct all experiments on corporate bond trades reported through
FINRA's Trade Reporting and Compliance Engine (TRACE).

\noindentparagraph{Temporal Splits.}
We use separate periods for context engineering and final evaluation. Prompt templates, structured CoT
schemas, and validation rules are developed on Apr.~1--15, 2025
(a volatile period) and Oct.~1--15, 2025 (a calm period), with the timestamps presented to the LLMs shifted forward by two years to reduce the risk of LLM
memorization. These periods are used only for context engineering,
including selecting the confidence threshold $\tau = 7$ and the
synthesizer's 30\% disagreement threshold; no model parameters are
learned, and these settings are held fixed across all evaluation periods.
We evaluate on six biweekly periods from February to May 2026.

\noindentparagraph{Evaluation Sample.}
For each evaluation period, trades are stratified by trailing 30-day
volume into five liquidity buckets: 0--1M, 1M--10M, 10M--37M,
37M--100M, and 100M+. We evaluate institutional trades with
a notional size of at least \$250K. To align the benchmark with
institutional dealer--client risk pricing, we apply pre-specified,
model-independent filters when constructing the evaluation sample.
For example, we exclude inter-dealer, alternative trading system,
and overnight trades, which reflect different trading economics,
as well as cancelled or superseded reports and observations with
invalid or extreme yield or spread values. These filters apply only
to trades retained for evaluation; historical trades available as
model evidence remain unfiltered, subject to the maximum 60-day
lookback window. 

Except for the most illiquid bucket (0--1M), the
other liquidity buckets are sampled from (4,000 trades per liquidity bucket)
such that experimental costs are reasonable (both time and dollar amount). Sampling takes into account issuer
and temporal diversity.
After filtering, the final counts fall below 4,000 trades per
bucket. All methods are run on the same filtered evaluation sample,
which is summarized in Table~\ref{tab:dataset}.

\noindentparagraph{Inference Cost.}
On Feb.~1--15, 2026, \ourChap{}-Opus takes a mean of 57--142\,s and
uses 12.4K--68.4K input and 1.2K--4.4K output tokens per trade, from
the most liquid (100M+) to the least liquid (0--1M) bucket. At Opus~4.6
list prices (\$5 and \$25 per million input and output tokens), this
corresponds to an indicative cost of \$0.09--\$0.45 per trade.

\begin{table}[t]
\caption{\normalfont Evaluation dataset summary (all periods in 2026). Liquidity
buckets are defined by the 30-day trading volume preceding each trade. The table
reports the number of evaluation trades (the number of unique bonds).}
\label{tab:dataset}
\resizebox{\columnwidth}{!}{%
\begin{tabular}{lrrrrr}
\toprule
\textbf{Period} & \textbf{0--1M} & \textbf{1M--10M} & \textbf{10M--37M} & \textbf{37M--100M} & \textbf{100M+} \\
\midrule
Feb 1--15 & 431 (413) & 3,276 (2,246) & 3,766 (2,638) & 3,736 (2,233) & 3,699 (1,331) \\
Feb 15--Mar 1 & 427 (391) & 2,996 (2,142) & 3,763 (2,651) & 3,718 (2,237) & 3,659 (1,253) \\
Mar 1--15 & 503 (467) & 3,301 (2,278) & 3,789 (2,598) & 3,723 (2,242) & 3,694 (1,315) \\
Mar 15--Apr 1 & 740 (663) & 3,542 (2,470) & 3,757 (2,615) & 3,718 (2,331) & 3,693 (1,469) \\
Apr 1--15 & 369 (341) & 3,178 (2,105) & 3,737 (2,619) & 3,741 (2,279) & 3,649 (1,391) \\
Apr 15--May 1 & 685 (629) & 3,739 (2,580) & 3,740 (2,623) & 3,732 (2,300) & 3,649 (1,308) \\
\bottomrule
\end{tabular}%
}
\end{table}

\begin{table*}[t!]
\centering
\caption{\normalfont \ourChap{} with Opus 4.6 and GPT-5.5 versus the\ baselines on a calm period (Feb 1--15) and a volatile period (Apr 1--15) period, 2026 (matched support; bps). \ourChap{} values are reported as mean\,$\pm$\,standard error ($\sigma/\sqrt{5}$) over five runs. \emph{Avg} is the unweighted mean of the five buckets; \emph{Wtd Avg} weights each bucket by its number of evaluation trades (Table~\ref{tab:dataset}). \textbf{Green} and yellow shading indicate the best and second-best values in each row for each metric.}
\label{tab:main_results}
\setlength{\tabcolsep}{4pt}
\fontsize{7}{7}\selectfont
\begin{tabular}{@{}ll *{7}{cc}@{}}
\toprule
 & & \multicolumn{2}{c}{\textbf{Chronos2-CF}} & \multicolumn{2}{c}{\textbf{Chronos2-Attn}} & \multicolumn{2}{c}{\textbf{LightGBM}} & \multicolumn{2}{c}{\textbf{CoT-LLM (GPT-5.5)}} & \multicolumn{2}{c}{\textbf{CoT-LLM (Opus 4.6)}} & \multicolumn{2}{c}{\textbf{\ourChap{}-GPT}} & \multicolumn{2}{c}{\textbf{\ourChap{}-Opus}} \\
\cmidrule(lr){3-4}\cmidrule(lr){5-6}\cmidrule(lr){7-8}\cmidrule(lr){9-10}\cmidrule(lr){11-12}\cmidrule(lr){13-14}\cmidrule(lr){15-16}
\textbf{Period} & \textbf{Bucket} & MAE & MedAE & MAE & MedAE & MAE & MedAE & MAE & MedAE & MAE & MedAE & MAE & MedAE & MAE & MedAE \\
\midrule
\multirow[c]{7}{*}{\shortstack[l]{\textit{Feb 1--15}\\\textit{(calm)}}} & 0--1M & 57.30 & 14.65 & 56.89 & 14.71 & 44.80 & 13.45 & 40.59 & 12.54 & 41.71 & 10.12 & \cellcolor{yellow!15}30.51\,{\scriptsize$\pm$0.16} & \cellcolor{yellow!15}8.60\,{\scriptsize$\pm$0.12} & \cellcolor{green!15}\textbf{29.31}\,{\scriptsize$\pm$0.47} & \cellcolor{green!15}\textbf{8.32}\,{\scriptsize$\pm$0.10} \\
 & 1--10M & 15.82 & 4.94 & 15.88 & 4.95 & \cellcolor{green!15}\textbf{13.70} & 5.15 & 16.69 & 4.54 & 15.25 & 4.55 & 15.52\,{\scriptsize$\pm$0.08} & \cellcolor{yellow!15}3.98\,{\scriptsize$\pm$0.01} & \cellcolor{yellow!15}14.32\,{\scriptsize$\pm$0.03} & \cellcolor{green!15}\textbf{3.94}\,{\scriptsize$\pm$0.02} \\
 & 10--37M & 12.24 & 3.90 & 12.29 & 3.87 & 10.18 & 3.81 & 10.61 & 3.37 & \cellcolor{green!15}\textbf{9.40} & 3.21 & 9.83\,{\scriptsize$\pm$0.03} & \cellcolor{yellow!15}2.95\,{\scriptsize$\pm$0.02} & \cellcolor{yellow!15}9.58\,{\scriptsize$\pm$0.03} & \cellcolor{green!15}\textbf{2.92}\,{\scriptsize$\pm$0.01} \\
 & 37--100M & 7.29 & 2.82 & 7.22 & 2.82 & 5.62 & 2.59 & 5.62 & 2.33 & \cellcolor{green!15}\textbf{5.24} & 2.32 & 5.31\,{\scriptsize$\pm$0.02} & \cellcolor{green!15}\textbf{2.03}\,{\scriptsize$\pm$0.01} & \cellcolor{yellow!15}5.31\,{\scriptsize$\pm$0.01} & \cellcolor{yellow!15}2.15\,{\scriptsize$\pm$0.01} \\
 & 100M+ & 4.48 & 1.89 & 4.47 & 1.89 & 4.24 & 1.90 & 3.91 & 1.59 & 3.58 & 1.66 & \cellcolor{green!15}\textbf{3.25}\,{\scriptsize$\pm$0.02} & \cellcolor{green!15}\textbf{1.30}\,{\scriptsize$\pm$0.01} & \cellcolor{yellow!15}3.33\,{\scriptsize$\pm$0.03} & \cellcolor{yellow!15}1.38\,{\scriptsize$\pm$0.00} \\
\cmidrule(l){2-16}
 & \emph{Avg} & 19.42 & 5.64 & 19.35 & 5.65 & 15.71 & 5.38 & 15.48 & 4.87 & 15.03 & 4.37 & \cellcolor{yellow!15}12.88\,{\scriptsize$\pm$0.02} & \cellcolor{yellow!15}3.77\,{\scriptsize$\pm$0.02} & \cellcolor{green!15}\textbf{12.37}\,{\scriptsize$\pm$0.09} & \cellcolor{green!15}\textbf{3.74}\,{\scriptsize$\pm$0.02} \\
 & \emph{Wtd Avg} & 11.16 & 3.67 & 11.16 & 3.67 & 9.34 & 3.60 & 9.90 & 3.19 & 9.13 & 3.10 & \cellcolor{yellow!15}8.91\,{\scriptsize$\pm$0.01} & \cellcolor{green!15}\textbf{2.70}\,{\scriptsize$\pm$0.00} & \cellcolor{green!15}\textbf{8.57}\,{\scriptsize$\pm$0.02} & \cellcolor{yellow!15}2.73\,{\scriptsize$\pm$0.00} \\
\midrule
\multirow[c]{7}{*}{\shortstack[l]{\textit{Apr 1--15}\\\textit{(volatile)}}} & 0--1M & 77.74 & 19.93 & 80.88 & 19.24 & 65.45 & 21.74 & 56.33 & 16.64 & 56.90 & 16.97 & \cellcolor{yellow!15}49.96\,{\scriptsize$\pm$0.50} & \cellcolor{yellow!15}12.57\,{\scriptsize$\pm$0.21} & \cellcolor{green!15}\textbf{47.20}\,{\scriptsize$\pm$0.40} & \cellcolor{green!15}\textbf{12.26}\,{\scriptsize$\pm$0.10} \\
 & 1--10M & 20.42 & 6.31 & 19.69 & 6.25 & 20.29 & 9.25 & 21.10 & 5.88 & \cellcolor{yellow!15}17.96 & 5.98 & 19.18\,{\scriptsize$\pm$0.13} & \cellcolor{yellow!15}4.98\,{\scriptsize$\pm$0.02} & \cellcolor{green!15}\textbf{17.63}\,{\scriptsize$\pm$0.25} & \cellcolor{green!15}\textbf{4.74}\,{\scriptsize$\pm$0.02} \\
 & 10--37M & 13.07 & 4.72 & 13.21 & 4.61 & 12.26 & 5.71 & 12.08 & 4.07 & 10.73 & 4.12 & \cellcolor{yellow!15}10.51\,{\scriptsize$\pm$0.05} & \cellcolor{yellow!15}3.57\,{\scriptsize$\pm$0.01} & \cellcolor{green!15}\textbf{10.13}\,{\scriptsize$\pm$0.04} & \cellcolor{green!15}\textbf{3.48}\,{\scriptsize$\pm$0.02} \\
 & 37--100M & 8.40 & 3.74 & 8.51 & 3.63 & 7.66 & 3.77 & 7.81 & 3.24 & 7.10 & 3.29 & \cellcolor{green!15}\textbf{6.42}\,{\scriptsize$\pm$0.02} & \cellcolor{green!15}\textbf{2.79}\,{\scriptsize$\pm$0.01} & \cellcolor{yellow!15}6.43\,{\scriptsize$\pm$0.01} & \cellcolor{yellow!15}2.80\,{\scriptsize$\pm$0.02} \\
 & 100M+ & 4.71 & 2.41 & 4.64 & 2.35 & 5.06 & 2.52 & 4.52 & 2.07 & 4.53 & 2.21 & \cellcolor{yellow!15}3.87\,{\scriptsize$\pm$0.00} & \cellcolor{green!15}\textbf{1.74}\,{\scriptsize$\pm$0.01} & \cellcolor{green!15}\textbf{3.86}\,{\scriptsize$\pm$0.01} & \cellcolor{yellow!15}1.76\,{\scriptsize$\pm$0.00} \\
\cmidrule(l){2-16}
 & \emph{Avg} & 24.87 & 7.42 & 25.39 & 7.22 & 22.14 & 8.60 & 20.37 & 6.38 & 19.44 & 6.51 & \cellcolor{yellow!15}17.99\,{\scriptsize$\pm$0.09} & \cellcolor{yellow!15}5.13\,{\scriptsize$\pm$0.04} & \cellcolor{green!15}\textbf{17.05}\,{\scriptsize$\pm$0.09} & \cellcolor{green!15}\textbf{5.01}\,{\scriptsize$\pm$0.02} \\
 & \emph{Wtd Avg} & 13.02 & 4.62 & 12.99 & 4.52 & 12.37 & 5.59 & 12.18 & 4.07 & 10.99 & 4.16 & \cellcolor{yellow!15}10.68\,{\scriptsize$\pm$0.03} & \cellcolor{yellow!15}3.45\,{\scriptsize$\pm$0.01} & \cellcolor{green!15}\textbf{10.18}\,{\scriptsize$\pm$0.05} & \cellcolor{green!15}\textbf{3.37}\,{\scriptsize$\pm$0.00} \\
\bottomrule
\end{tabular}

\end{table*}

\subsection{Baselines}\label{sec:baselines}

\noindentparagraph{Last Trade.}
For each query, Last Trade predicts the target bond's yield using the most recent prior trade for the same bond and reporting-party side, restricted to trades with a notional above \$5K. If no qualifying prior trade is available, no prediction is produced.

\noindentparagraph{LightGBM.}
We train a LightGBM model in a residual-learning framework: it predicts the
yield's deviation from an initialization (the most recent same-bond trade yield, falling back to a same-rating cross-bond yield).
Its 67 \emph{hand-crafted} features summarize bond attributes and the most recent same-bond and same-rating cross-bond trades, applied through a fixed featurization regardless of a bond's liquidity or market regime.

\noindentparagraph{Chronos-2.}
Chronos-2~\cite{ansari2025chronos2} is a state-of-the-art pretrained TSFM.
We report two variants. \emph{Chronos2-CF} forecasts using only the target bond's history. It starts from a short lookback context, falls back to a longer lookback context when no prediction can be made, and finally to a cohort fallback---the most recent trade from the same-rating cohort---when the prediction context still contains no trades.
\emph{Chronos2-Attn} attends over same-rating comparable series with its
cross-series \emph{group attention} mechanism.

\noindentparagraph{CoT-LLM.}
We include a CoT-prompting baseline (``think step by step'') with the same LLM backbone as \ourChap. The prompt includes the same point-in-time bond
attributes and available historical-trade pool, but does not use SHARP’s multi-agent cohort hierarchy, confidence-based routing, or online error correction.

\subsection{Evaluation Protocol and Metrics}
\noindentparagraph{Trade-Level Evaluation Protocol.}
Each retained TRACE trade defines a query at its execution time for the corresponding bond and observed reporting-party side.
Models use point-in-time bond attributes and only historical trades
whose TRACE reporting times precede the query time. The trade's
notional size is used only offline to determine sample eligibility
and is not included in the query; its TRACE-reported yield is
withheld from the models and used only for evaluation.

\noindentparagraph{Metrics.}
All predictions are converted to the yield domain before evaluation.
For each trade, we compute the absolute difference between the
predicted and TRACE-reported yields, expressed in basis points.
We report the mean (MAE) and median (MedAE) grouped by
evaluation period and liquidity bucket. Metrics are computed on matched support, defined as
the subset of the evaluation sample for which all compared methods
produce valid predictions.

\begin{figure*}[t]
  \centering
  \includegraphics[width=\textwidth]{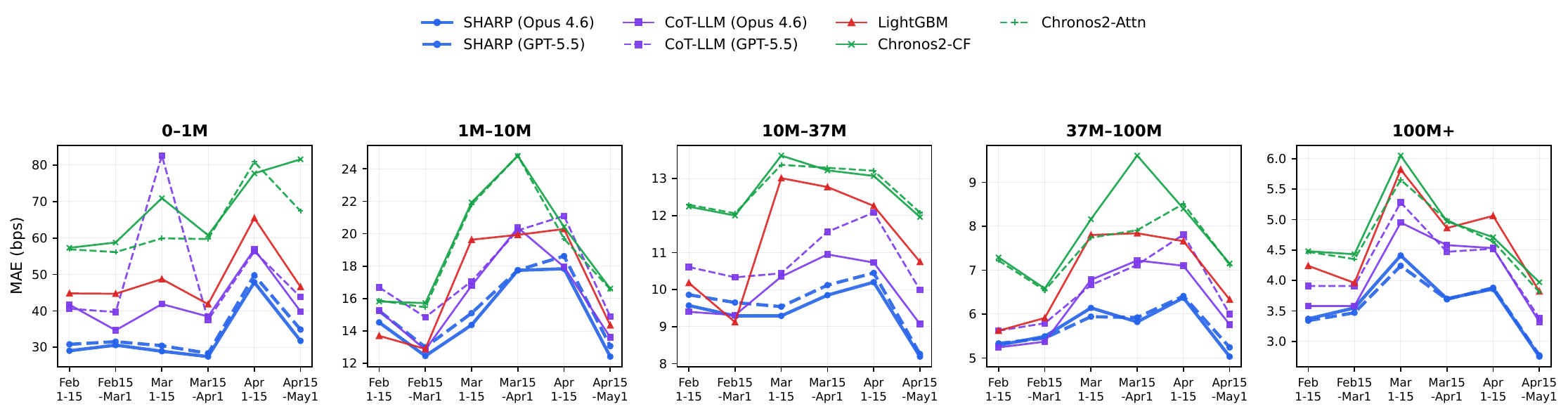}
  \caption{\normalfont MAE (bps) across six biweekly evaluation periods (Feb--May 2026) by liquidity tier. \ourChap{} (blue) is compared with the CoT LLM (purple), LightGBM (red), Chronos-2 cohort-fallback (Chronos2-CF, solid green), and Chronos-2 cross-bond attention (Chronos2-Attn, dashed green). For the \ourChap{} and CoT-LLM variants, solid lines denote the Opus 4.6 backbone and dashed lines the GPT-5.5 backbone.}
  \label{fig:multiperiod}
\end{figure*}

\begin{table}[t!]
\centering
\caption{\normalfont \ourChap{}-Opus vs.\ the last-trade baseline across buckets.}
\label{tab:opus_last_trade_by_bucket}
\setlength{\tabcolsep}{3pt}
\fontsize{7}{7}\selectfont
\begin{tabular}{@{}llr *{2}{cc}@{}}
\toprule
 & & &
 \multicolumn{2}{c}{\textbf{Last Trade}} &
 \multicolumn{2}{c}{\textbf{\ourChap{}-Opus}} \\
\cmidrule(lr){4-5}\cmidrule(lr){6-7}
\textbf{Period} &
\textbf{Bucket} &
\textbf{Support} &
MAE & MedAE &
MAE & MedAE \\
\midrule
\multirow[c]{5}{*}{\shortstack[l]{\textit{Feb 1--15}\\\textit{(calm)}}}
 & 0--1M
 & 221
 & 23.09
 & 6.67
 & \cellcolor{green!15}\textbf{21.49}
 & \cellcolor{green!15}\textbf{5.56} \\
 & 1M--10M
 & 3{,}110
 & 16.39
 & 5.52
 & \cellcolor{green!15}\textbf{14.19}
 & \cellcolor{green!15}\textbf{3.78} \\
 & 10M--37M
 & 3{,}747
 & 12.19
 & 4.13
 & \cellcolor{green!15}\textbf{9.49}
 & \cellcolor{green!15}\textbf{2.82} \\
 & 37M--100M
 & 3{,}728
 & 7.15
 & 2.84
 & \cellcolor{green!15}\textbf{5.23}
 & \cellcolor{green!15}\textbf{2.08} \\
 & 100M+
 & 3{,}693
 & 5.85
 & 2.19
 & \cellcolor{green!15}\textbf{3.26}
 & \cellcolor{green!15}\textbf{1.35} \\
\midrule
\multirow[c]{5}{*}{\shortstack[l]{\textit{Apr 1--15}\\\textit{(volatile)}}}
 & 0--1M
 & 200
 & 34.62
 & 12.19
 & \cellcolor{green!15}\textbf{29.99}
 & \cellcolor{green!15}\textbf{9.00} \\
 & 1M--10M
 & 3{,}026
 & 25.26
 & 7.40
 & \cellcolor{green!15}\textbf{17.47}
 & \cellcolor{green!15}\textbf{4.45} \\
 & 10M--37M
 & 3{,}725
 & 15.28
 & 5.32
 & \cellcolor{green!15}\textbf{9.95}
 & \cellcolor{green!15}\textbf{3.38} \\
 & 37M--100M
 & 3{,}729
 & 9.28
 & 4.18
 & \cellcolor{green!15}\textbf{6.31}
 & \cellcolor{green!15}\textbf{2.75} \\
 & 100M+
 & 3{,}638
 & 5.90
 & 2.73
 & \cellcolor{green!15}\textbf{3.79}
 & \cellcolor{green!15}\textbf{1.72} \\
\bottomrule
\end{tabular}%
\vspace{-0.2cm}
\end{table}

\section{Experimental Results}\label{sec:results}

\subsection{Results Across Time Periods}
\label{sec:results-across-periods}

Figure~\ref{fig:multiperiod} plots MAE for all six biweekly periods from
February to May 2026 across the five liquidity tiers.
Due to space constraints, Table~\ref{tab:main_results} reports detailed MAE and
MedAE results for two representative periods: Feb~1--15, a calm period, and
Apr~1--15, a volatile period.
The Opus- and GPT-backed \ourChap{} variants are evaluated on the same support against
their same-backbone CoT-LLMs, as well as LightGBM, Chronos2-CF, and
Chronos2-Attn baselines.
The Avg row is the plain unweighted mean of the five per-bucket values. The Wtd Avg row instead weights each bucket by its number of evaluation trades in Table~\ref{tab:dataset}.

As expected, accuracy falls as liquidity drops; see the change in $y$-axis scale
from the leftmost plot (least liquid) to rightmost plot (most liquid). It also
falls as volatility rises: for every liquidity bucket, MAE is lower in the calm
period (Feb 1-15) than in the volatile period (Apr 1-15).
Across all liquidity buckets and all six periods, \ourChap{} with either Opus
or GPT matches or beats the baselines in nearly every data split. \ourChap{}-Opus has the best performance across all time periods
and liquidity buckets, achieving the lowest MAE in 25 of 30 cells and the lowest
MedAE in 28 of 30 when compared only with baselines that include the Opus-backed CoT-LLM. \ourChap{}-GPT achieves the lowest MAE in 27 of 30 cells and the lowest MedAE
in 29 of 30 cells when compared only with baselines that include the GPT-backed CoT-LLM.
The few exceptions occur in the more liquid tiers during the calm February
periods, where either LightGBM or CoT-LLM wins by less than 2 bps.

Relative to Chronos-2 and the same-backbone CoT-LLM in Table~\ref{tab:main_results},
the largest gains occur in the challenging 0--1M bucket.
\ourChap{}-Opus reaches 29--47 bps MAE against 41--56 bps for
CoT-LLM, a 16--28\% reduction.
On the most liquid 100M+ tier, the margin narrows to 3.3--3.9 bps versus
3.6--4.5 bps.
Against Chronos-2, \ourChap{}-Opus reduces MAE in every bucket of both periods,
by 28--34 bps (39--49\%) in the 0--1M bucket and by 10--27\% elsewhere.
Relative to LightGBM, the margin instead widens with volatility: the gap grows
from 3.3 to 5.1 bps in the Avg row and from 0.8 to 2.2 bps in the Wtd Avg row,
from the calm Feb 1--15 period to the volatile Apr 1--15 period.
\ourChap{}-GPT shows the same three patterns, with slightly smaller margins.

Table~\ref{tab:opus_last_trade_by_bucket} compares SHARP-Opus with Last Trade, a strong
baseline for liquid bonds, and shows that SHARP-Opus has lower MAE and MedAE in every bucket.
Its support is smaller than in Table~\ref{tab:main_results}
because Last Trade abstains without a qualifying prior trade, whereas \ourChap{}
prices every trade in the evaluation sample; the difference in support is thus
\ourChap{}'s additional coverage.
This coverage advantage grows as liquidity falls: Last Trade prices only
51--54\% of the 0--1M trades and about 95\% of the 1--10M trades, versus at least
99.5\% in the three more liquid buckets.
Values across the two tables are therefore not directly comparable.
Against Last Trade, however, \ourChap{}-Opus's relative MAE improvement is
smallest in the 0--1M bucket (7--13\%, versus 13--44\% in the more liquid
buckets).
This reflects the filtered support: in the 0--1M bucket, Last Trade is scored
only on trades whose bond has a qualifying prior same-side trade, a subset that
favors Last Trade because the most recent print is already informative.
This subset is also easier for \ourChap{}-Opus, whose 0--1M MAE drops to
21--30 bps from 29--47 bps on the full support in Table~\ref{tab:main_results}.

\subsection{Variability Analysis}
Because \ourChap{} makes multiple LLM calls (calls to a vendor API on demand), repeated
runs on the same trades can give different predictions.
To measure this run-to-run variability, we ran \ourChap{} five times on the two periods shown in
Table~\ref{tab:main_results} and reported the
standard errors ($\sigma/\sqrt{5}$) of the per-bucket MAE and MedAE.
Raw standard deviations ($\sigma$) can be recovered by multiplying them by
$\sqrt{5}$.
Variability is small relative to the errors themselves: at most $\sim$1~bps of
MAE on the most illiquid 0--1M bucket and well below 0.1~bps on the liquid
tiers. The shrinkage with increasing liquidity is in line with error levels
themselves.
The $\sigma$ of the aggregate (five-bucket average) error is nearly the same in
both regimes for \ourChap-Opus and slightly elevated in the volatile period
for \ourChap-GPT.

\subsection{Adaptation and Confidence Analysis}\label{sec:adaptation}

\noindentparagraph{Spatial adaptation.} Table~\ref{tab:routing} shows how routing decisions and cohort breadth respond to liquidity and market regime.
The routing depth (mean number of agents used) falls with increasing liquidity; the more illiquid the bond, the more likely more agents
are used to price the trade.
Routing depth also increases with 
volatility; \ourChap{} uses more agents on average and routes more predictions to each of the ObsComp agents, with the one partial exception being the most illiquid 0--1M bucket,
where the regime effect may be muted because of constraints on raw-trade availability rather than pricing confidence.
Many target bonds and cohorts lack recent trades, preventing Agent 1 from pricing alone and some ObsComp agents from being invoked.

\begin{figure}[t]
\centering
\includegraphics[width=0.75\columnwidth]{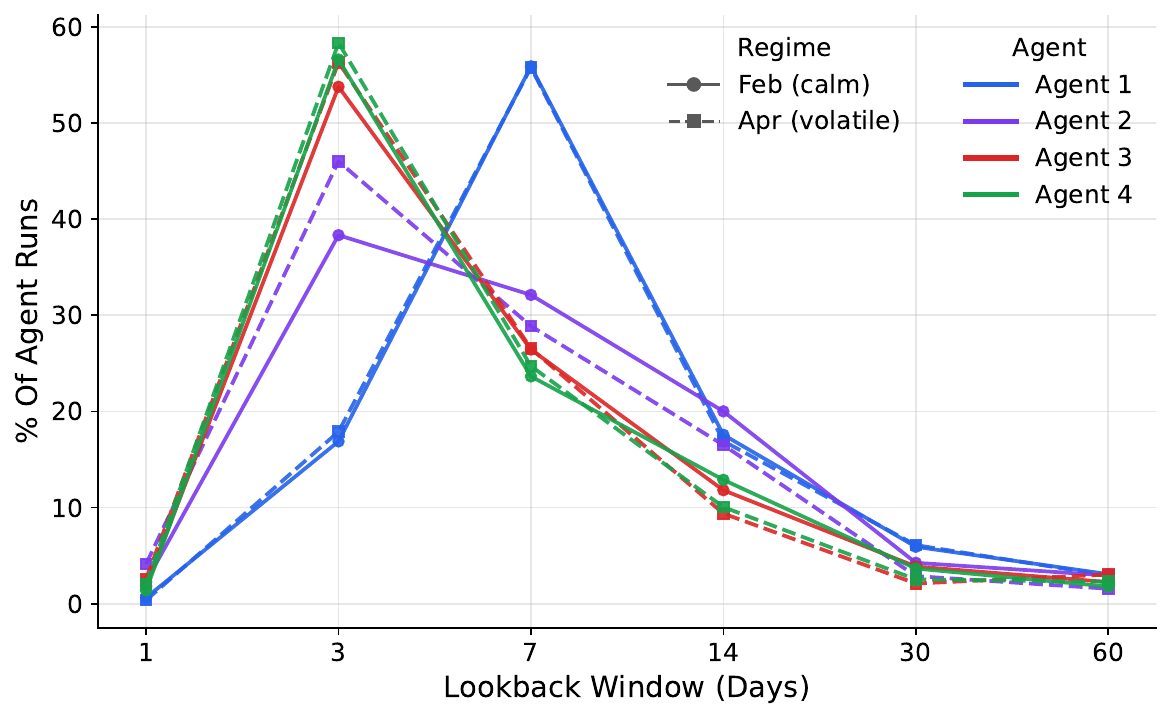}
\caption{\normalfont Lookback-window distribution per agent, calm (Feb 1--15) vs.\ volatile (Apr 1--15) 2026.}
\label{fig:lookback}
\vspace{-0.3cm}
\end{figure}

\noindentparagraph{Temporal adaptation.} Table~\ref{tab:lookback_bucket} shows the mean lookback window across liquidity buckets and agents for the Feb 1-15 period.
As liquidity increases, the lookback window shrinks.
Figure~\ref{fig:lookback} also shows that Agents 2--4 use shorter windows during the volatile Apr period compared to the calm Feb period. Agent~1's window distribution is essentially unchanged across two periods: it keeps a wider, conservative window to avoid missing the target bond's DirectObs trades, while its reasoning still anchors to the most relevant of those trades. 

\noindentparagraph{Pricing confidence.} Each \ourChap{} prediction carries a final
confidence score in $[0,10]$. Table~\ref{tab:conf_medae} shows that MAE and MedAE decrease as confidence increases, with a few exceptions in very-low-support confidence buckets, where outliers distort the estimates.
Because confidence is correlated with liquidity, we further verify that it
discriminates \emph{within} a liquidity tier rather than only acting as a
liquidity proxy: Table~\ref{tab:conf_split} splits each bucket at its median
confidence into a less- and a more-confident half. The more-confident half is
more accurate in every bucket in both regimes, with the error ratio higher for illiquid buckets.

\begin{table}[t]
\centering
\caption{\normalfont Routing behavior of the \ourChap{}-Opus by liquidity tier in the calm (Feb 1--15) and\ volatile (Apr 1--15) periods of 2026. \textbf{\#ag}: mean number of agents run; \textbf{A1 Only}: \% priced by Agent~1 alone; \textbf{Used A2}/\textbf{Used A3}/\textbf{Used A4}: \% routed to Agent~2/3/4. Routes can skip intermediate agents, so the columns are not nested.}
\label{tab:routing}
\setlength{\tabcolsep}{1pt}
\fontsize{7}{7}\selectfont
\begin{tabular}{l ccccc ccccc}
\toprule
 & \multicolumn{5}{c}{\textit{Feb 1--15 (calm)}} & \multicolumn{5}{c}{\textit{Apr 1--15 (volatile)}} \\
\cmidrule(lr){2-6}\cmidrule(lr){7-11}
\textbf{Bucket} & \#ag & A1 & Used & Used & Used & \#ag & A1 & Used & Used & Used \\
 & & Only (\%) & A2 (\%) & A3 (\%) & A4 (\%) & & Only (\%) & A2 (\%) & A3 (\%) & A4 (\%) \\
\midrule
0--1M    & 2.37 &  9.9 & 42.9 & 52.8 & 73.5 & 2.44 & 11.6 & 40.4 & 49.3 & 78.1 \\
1--10M   & 1.82 & 47.2 & 22.0 & 25.6 & 35.8 & 1.98 & 42.5 & 28.1 & 31.1 & 40.7 \\
10--37M  & 1.34 & 76.8 &  8.1 & 12.3 & 13.5 & 1.49 & 67.4 & 12.9 & 17.5 & 18.2 \\
37--100M & 1.14 & 89.9 &  3.0 &  5.8 &  5.5 & 1.30 & 78.9 &  7.1 & 12.2 & 10.4 \\
100M+    & 1.09 & 93.2 &  1.9 &  4.1 &  3.2 & 1.17 & 87.8 &  5.4 &  6.4 &  4.9 \\
\bottomrule
\end{tabular}
\end{table}

\begin{table}[t]
\centering
\caption{\normalfont Mean lookback window (days) by liquidity bucket and agent for \ourChap{}-Opus during the calm Feb 1--15, 2026, period.}
\label{tab:lookback_bucket}
\setlength{\tabcolsep}{5pt}
\fontsize{7}{7}\selectfont
\begin{tabular}{l cccc}
\toprule
\textbf{Bucket} & \textbf{Agent 1} & \textbf{Agent 2} & \textbf{Agent 3} & \textbf{Agent 4} \\
\midrule
0--1M    & 51.8 & 15.0 & 12.5 & 11.4 \\
1--10M   & 18.6 & 10.0 &  8.8 &  7.9 \\
10--37M  &  9.2 &  6.2 &  5.1 &  4.9 \\
37--100M &  6.8 &  4.5 &  5.0 &  4.3 \\
100M+    &  5.1 &  3.6 &  3.2 &  3.5 \\
\bottomrule
\end{tabular}
\end{table}

\begin{table}[t]
\centering
\caption{\normalfont Mean and median absolute error (bps) of \ourChap{}-Opus by final confidence score, $c$ over Feb 1--15 and Apr 1--15, 2026 (all liquidity buckets; confidence~0 denotes no prediction and is omitted). \emph{Proportion}: \% of predictions at each level.}
\label{tab:conf_medae}
\setlength{\tabcolsep}{4pt}
\fontsize{7}{7.5}\selectfont
\resizebox{\columnwidth}{!}{%
\begin{tabular}{l cccccccccc}
\toprule
\textbf{Confidence} & 1 & 2 & 3 & 4 & 5 & 6 & 7 & 8 & 9 & 10 \\
\midrule
\textbf{MAE}   & 69.38 & 428.80 & 186.01 & 74.81 & 40.20 & 19.07 & 8.26 & 4.40 & 3.12 & 3.62 \\
\textbf{MedAE} & 43.74 & 35.12 & 39.62 & 19.85 & 9.71 & 6.11 & 3.05 & 1.87 & 1.12 & 0.22 \\
\textbf{Prop. (\%)} & 0.0 & 0.1 & 0.6 & 1.7 & 6.1 & 7.8 & 42.0 & 31.6 & 10.1 & 0.1 \\
\bottomrule
\end{tabular}%
}
\end{table}

\begin{table}[t]
\centering
\caption{\normalfont Within-bucket confidence discrimination for \ourChap{}-Opus, calm (Feb 1--15) vs.\ volatile (Apr 1--15) 2026. Trades in each liquidity bucket are split at the bucket's median confidence into a less- and a more-confident half. \emph{Less}/\emph{More}: each half's error (bps); $\times$: less-confident error $\div$ more-confident error.}
\label{tab:conf_split}
\setlength{\tabcolsep}{3pt}
\fontsize{7}{7}\selectfont
\resizebox{\columnwidth}{!}{%
\begin{tabular}{l cc c cc c cc c cc c}
\toprule
 & \multicolumn{6}{c}{\textit{Feb 1--15 (calm)}} & \multicolumn{6}{c}{\textit{Apr 1--15 (volatile)}} \\
\cmidrule(lr){2-7}\cmidrule(lr){8-13}
 & \multicolumn{3}{c}{\textbf{MedAE}} & \multicolumn{3}{c}{\textbf{MAE}} & \multicolumn{3}{c}{\textbf{MedAE}} & \multicolumn{3}{c}{\textbf{MAE}} \\
\cmidrule(lr){2-4}\cmidrule(lr){5-7}\cmidrule(lr){8-10}\cmidrule(lr){11-13}
\textbf{Bucket} & Less & More & $\times$ & Less & More & $\times$ & Less & More & $\times$ & Less & More & $\times$ \\
\midrule
0--1M    & 15.1 & 5.1 & 3.0 & 55.5 & 18.0 & 3.1 & 19.3 & 8.6 & 2.2 & 148.2 & 34.1 & 4.3 \\
1--10M   &  5.5 & 2.8 & 1.9 & 32.8 &  6.9 & 4.7 &  7.2 & 3.0 & 2.4 &  33.4 & 10.8 & 3.1 \\
10--37M  &  3.9 & 2.2 & 1.8 & 16.8 &  6.3 & 2.7 &  4.7 & 2.7 & 1.8 &  15.7 &  6.5 & 2.4 \\
37--100M &  2.6 & 1.7 & 1.5 &  9.5 &  3.8 & 2.5 &  3.7 & 2.3 & 1.6 &   8.9 &  4.9 & 1.8 \\
100M+    &  1.7 & 1.2 & 1.4 &  4.5 &  2.5 & 1.8 &  2.2 & 1.3 & 1.7 &   5.2 &  2.7 & 1.9 \\
\bottomrule
\end{tabular}%
}
\end{table}

\subsection{Component Analysis}

\begin{table}[t]
\centering
\caption{\normalfont Component ablations on the volatile Apr 1--15, 2026 period. Each block truncates part of the pipeline and reports its MAE (bps) next to the full \ourChap{} pipeline (A1--4), evaluated on that comparison's matched support $N$: \textbf{DirectObs} (Agent~1 only), \textbf{ObsComp} (Agents 2--4), and truncations after Agent~2 (\textbf{A1--2}) and Agent~3 (\textbf{A1--3}). Green shading marks the lower MAE within each pair.}
\label{tab:directobs_obscomp_ablation}
\setlength{\tabcolsep}{2pt}
\fontsize{9}{10}\selectfont
\resizebox{\columnwidth}{!}{%
  \begin{tabular}{l ccc ccc ccc ccc}
  \toprule
   & \multicolumn{3}{c}{\textbf{DirectObs-Only}} & \multicolumn{3}{c}{\textbf{ObsComp-Only}} & \multicolumn{3}{c}{\textbf{Trunc.\ A1--2}} & \multicolumn{3}{c}{\textbf{Trunc.\ A1--3}} \\
  \cmidrule(lr){2-4}\cmidrule(lr){5-7}\cmidrule(lr){8-10}\cmidrule(lr){11-13}
  \textbf{Bucket} & \textbf{A1} & \textbf{\ourChap} & $N$ & \textbf{A2--4} & \textbf{\ourChap} & $N$ & \textbf{A1--2} & \textbf{\ourChap} & $N$ & \textbf{A1--3} & \textbf{\ourChap} & $N$ \\
  \midrule
  0--1M    & 36.92 & \cellcolor{green!15}\textbf{34.19} & 317  & 49.50 & \cellcolor{green!15}\textbf{48.08} & 366  & 40.31 & \cellcolor{green!15}\textbf{36.69} & 336  & 44.71 & \cellcolor{green!15}\textbf{42.55} & 357 \\
  1--10M   & 18.64 & \cellcolor{green!15}\textbf{17.83} & 3180 & \cellcolor{green!15}\textbf{16.42} & 17.84 & 3180 & 18.26 & \cellcolor{green!15}\textbf{17.83} & 3180 & 17.96 & \cellcolor{green!15}\textbf{17.83} & 3180 \\
  10--37M  & 10.39 & \cellcolor{green!15}\textbf{10.20} & 3737 & 10.46 & \cellcolor{green!15}\textbf{10.20} & 3737 & 10.33 & \cellcolor{green!15}\textbf{10.20} & 3737 & 10.28 & \cellcolor{green!15}\textbf{10.20} & 3737 \\
  37--100M & 6.44  & \cellcolor{green!15}\textbf{6.37}  & 3741 & 6.85  & \cellcolor{green!15}\textbf{6.35}  & 3741 & 6.42  & \cellcolor{green!15}\textbf{6.37}  & 3741 & \cellcolor{green!15}\textbf{6.36}  & 6.37 & 3741 \\
  100M+    & 3.88  & \cellcolor{green!15}\textbf{3.86}  & 3649 & 4.14  & \cellcolor{green!15}\textbf{3.86}  & 3649 & 3.87  & \cellcolor{green!15}\textbf{3.86}  & 3649 & 3.89  & \cellcolor{green!15}\textbf{3.86} & 3649 \\
  \bottomrule
  \end{tabular}%
  }
  \vspace{-0.32cm}
\end{table}

We ablate \ourChap along two axes on the volatile Apr 1--15 period (Table~\ref{tab:directobs_obscomp_ablation}): (1) the  DirectObs-only (Agent~1, DO) and ObsComp-only (Agents 2--4, OC) pathways and (2) truncations after Agent~2 (A1--2) or Agent~3 (A1--3). Truncating after Agent~1 is equivalent to DO. Each ablated configuration is compared with the full \ourChap{} pipeline (A1--4) on its matched support. These ablations examine how accuracy and coverage change when the evidence hierarchy is truncated or one evidence pathway is removed.
For OC, we allow Agents 2--4 to see trades for all bonds in their cohorts, including DO trades. However, Agents 2--4 do not see the output of Agent 1.

Using the full \ourChap{} pipeline increases coverage compared with a single pathway or a truncated pipeline. The progression is clearest in the most illiquid 0--1M bucket, where support grows from 317 trades under A1-only to 336 under A1--2, 357 under A1--3, and 369 under A1--4. Thus the full pipeline closes the remaining coverage gap by making use of more evidence. Note that the evaluation trades are biased towards more-liquid bonds. When we price on all TRACE-eligible bonds, the coverage gaps between the reduced and full pipelines are much larger than those shown here.

In terms of accuracy, the ablations show that the benefit of combining DirectObs and ObsComp is strongest for the least-liquid bonds.
In the 0--1M bucket, full \ourChap{} improves MAE relative to both DirectObs-only and ObsComp-only on their respective matched supports.
In the 1--10M bucket, however, ObsComp-only achieves lower MAE than the full pipeline (16.42 vs.\ 17.84 bps), indicating that adding DirectObs can occasionally reduce accuracy.
Improvements are smaller in more liquid buckets.
Similarly, progressively broader ObsComp agents provide their clearest improvement in the 0--1M bucket, while their incremental contribution becomes small or non-monotonic as liquidity increases.
Thus, Table~\ref{tab:directobs_obscomp_ablation} shows that the full pipeline improves on each ablated configuration in 18 of the 20 comparisons; the two exceptions are ObsComp-only in the 1--10M bucket and A1--3 in the 37--100M bucket (6.36 vs.\ 6.37 bps).

\subsection{Evaluating Chain-of-Thought Reasoning}
\label{sec:rationale-eval-main}
The CoT output by \ourChap agents includes a natural-language
rationale for each prediction. Human annotation at scale is
expensive because evaluating one rationale requires inspecting
comparable trades, assessing their relevance, and following several
numerical adjustments. We therefore use Claude Sonnet~4.6 in a
two-part, \textbf{label-free, LLM-assisted protocol}.

\begin{figure}[t]
\centering
\includegraphics[width=.95\columnwidth]{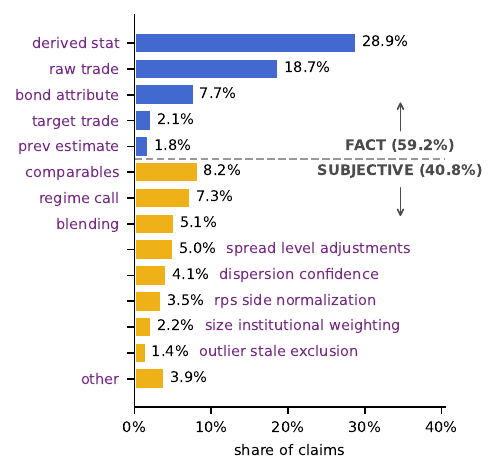}
\caption{\normalfont Distribution of claim types as a share of all claims for Feb 1-15, 2026.}
\label{fig:reasoning-dist-main}
\vspace{-0.4cm}
\end{figure}

The first part is a \textbf{taxonomy} of the arguments that the agents typically generate.
Much of what the agent outputs is subjective \emph{judgement} rather than fact.
Examples include which comparables are relevant, what regime changes it perceives,
and what adjustment to apply when a bond with a slightly different maturity has traded
recently.
We examined the rationales and grouped the recurring ones into a
codebook of claims, yielding five categories of verifiable \emph{facts}, and nine categories of \emph{subjective arguments}.
We designed and iterated an LLM prompt to decompose the CoT into atomic
\emph{claims}, and each claim is tagged with one of these 14 categories. In the interest of space, we are unable to detail all 14 categories, but the labels in Figure~\ref{fig:reasoning-dist-main} are indicative. 

The second part is a \textbf{verification} of the factual claims, following the
FActScore line of work~\citep{min2023}.
Facts are claims verifiable against a reference source: raw trade data, 
derived statistics (like mean, min, max), and bond attributes. After facts are extracted, they are
classified into ``Supported'' (S), ``Not Supported'' (NS), and ``Not Checkable'' (NC). The NC category contains claims that are fact-like but underspecified.  Among checkable claims, the S/NS identification is done by Python code that uses an LLM parser (also Sonnet 4.6)  to codify the appropriate pandas DataFrame queries.
A high precision, defined as $S/(S + NS)$, indicates that most automatically
checkable factual claims are supported by the retrieved evidence.
Because claim extraction and query construction are themselves LLM-assisted
and are not manually adjudicated at scale, we interpret this analysis as an
automated consistency check rather than a formal audit of the rationales.
\begin{table}[t]
  \centering
  \small
  \caption{\normalfont Evaluation of factual claims in the CoT.}
  \fontsize{7}{7}\selectfont
  \begin{tabular}{lrrrr}
  \toprule
  & \multicolumn{2}{c}{Feb 1-15, 2026} & \multicolumn{2}{c}{Apr 1-15, 2026} \\
  \cmidrule(lr){2-3}\cmidrule(lr){4-5}
  & Count & \% & Count & \% \\
  \midrule
  Factual claims            & 21{,}606 & 100.0 & 22{,}470 & 100.0 \\
  \quad Checkable (S$+$NS) & 16{,}059 & 74.3 & 16{,}768 & 74.6 \\
  \quad\quad Supported (S)     & 14{,}339 & 66.4 & 14{,}879 & 66.2 \\
  \quad\quad Not Supported (NS) &  1{,}720 &  8.0 &  1{,}889 &  8.4 \\
  \quad Not Checkable      &  5{,}547 & 25.7 &  5{,}702 & 25.4 \\
  \midrule
  Precision $S/(S{+}NS)$   & \multicolumn{2}{c}{0.893} & \multicolumn{2}{c}{0.887} \\
  \bottomrule
  \end{tabular}
\label{tab:grounding-main}
\vspace{-0.3cm}
\end{table}

Precision results for two periods are in Table~\ref{tab:grounding-main}. The agents present a high precision of about 89\%. Figure~\ref{fig:reasoning-dist-main} breaks the claims
down by category for Feb 1-15, as a share of each period's claims; the Apr profile is similar. The fact-subjective split is $\approx$60\%-40\%.   
Among factual claims, derived trade statistics alone is $\approx$29\% of all claims,
raw-trade retrieval is a further $\approx$19\%, and bond-attribute retrieval another
$\approx$8\%. The target trade category refers to prediction query information like query time and reporting-party side.
Among the subjective claims the four leading categories are: comparable selection
($\approx$8\%), that is, selecting which comparable trades to look at; regime calls ($\approx$7\%), which accounts for trend, drift, volatility; blend weighting between the agents
($\approx$5\%); and spread-level adjustments ($\approx$5\%) for bonds that are similar to the target bond.
This profile corroborates the \textbf{versatility} of \ourChap:
  \begin{itemize}[leftmargin=5mm]
      \item Tree-like reasoning: comparable selection, blending
      \item Time-series reasoning: regime calls, derived stats in certain time windows, stale trade exclusion
      \item Financial reasoning: spread adjustments for differences in trade side, size, maturity, coupon, and other attributes between the comparable trade and the target.
  \end{itemize} 

We complement the quantitative analysis with a few examples from our evaluation periods that demonstrate these reasoning categories in practice.

\noindentparagraph{Finding comparables.}
For HOMB~3.125 01/30/2032, a subordinated bank note with no trades, LightGBM
averages BBB$-$ bonds and predicts 4.89\%; \ourChap selects peers matched on
subordination, sector, rating, and maturity and predicts 10.83\% (actual:
10.31\%).

\noindentparagraph{Outlier filtering.}
When recent trades contain anomalies, \ourChap can ignore them and attend to the main cluster. This is not based on a specified method or threshold; the agent reasons autonomously. For LABL~8.625 10/01/2031, the two most recent trades were near 25.4\%, roughly 160~bps
below the day's main cluster around 27\%. LightGBM's prediction is pulled down to 25.23\%; Agent~1 sets those trades aside and prices from the cluster, predicting 27.19\% (actual: 27.10\%).

\noindentparagraph{Accounting for trade size.} For GS~2.64 02/24/2028, the most recent observations are odd-lot trades near
5.9\%, the latest at 5.94\%, nearly 190~bps above the main cluster near 4.05\%.
LightGBM is pulled up to 4.71\%, while Agent~1 sets these aside and predicts
4.05\% (actual: 4.06\%).

\noindentparagraph{Recency/side trade-off.} To price CPN~4.5 02/15/2028 (a sell) in a stable regime, the most recent trade was a buy at 4.80\%, yet \ourChap averaged recent sells, predicting 4.41\%
(actual yield: 4.41\%; LightGBM: 4.73\%).

\section{Related Work}

Recent bond-pricing work combines temporal recurrent neural network model with spatial bipartite graph neural networks ~\citep{zhou2022temporal}, learns supervised similarity measures for corporate bonds using random forest proximities~\citep{jeyapaulraj2022supervised}, develops proximity-based explanations and trust scores for bond prices and returns~\citep{rosaler2024enhanced}, 
and learns municipal-bond similarity using gradient-boosted decision trees to identify appropriate market comparables~\citep{preetha2024machine}.
Related machine-learning work has studied bond return predictability and risk premia. For example, \citet{bianchi2021bond} use nonlinear machine-learning methods with macroeconomic and yield-curve information to forecast bond excess returns. This differs from our setting, which focuses on intraday transaction-level nowcasting for individual corporate bonds.

Time series foundation models  learn transferable temporal representations from diverse collections of time series and demonstrate strong zero-shot and few-shot forecasting performance across a wide range of domains~\citep{ansari2024chronos,ansari2025chronos2,das2024decoder,woo2024unified}. Recent work investigates adapting these models to financial forecasting~\citep{alonso2026pretrainedtimeseriesfoundationmodels, rahimikia2025revisiting,ding2025delphyne}.

The growing literature on financial LLMs and agentic AI has been synthesized in several surveys covering models, benchmarks, architectures, and open research challenges~\cite{li2023large,saha2025large,dong-etal-2025-large}. General-purpose agentic time-series systems~\cite{das2026nexus,zhou-etal-2025-merit} could be adapted to financial forecasting.
Agentic finance research has focused on multi-agent trading~\citep{xiao2024trading,zhang2024multimodal}, memory-augmented financial decision making \citep{yu2024finmem}, portfolio construction and benchmarking \citep{li2025timetravel,li2026canllm}, and autonomous research workflows for hypothesis generation and model refinement \citep{li2025rdagent,liu-etal-2026-cognitive-alpha,han2026quantaalpha}. 
Agentic applications to corporate bond price nowcasting remain comparatively underexplored. 
Our work introduces an agentic pipeline for trade-level corporate bond pricing that combines adaptive hierarchical reasoning with dynamic bond-cohort and temporal evidence selection. Structured quantitative CoTs are employed to reduce potential LLM hallucinations.

\section{Limitations}

Our component ablations isolate the cohort hierarchy and routing depth but do
not separately identify the effects of structured output, joint yield-spread
elicitation, online error correction, or synthesis; the reported improvements
should therefore primarily be interpreted at the system level.
Repeated-run standard errors measure stochastic LLM variability rather than
sampling uncertainty across trades.
In addition, our LLM-assisted rationale verification should be viewed as an
automated consistency check rather than a formal audit.

\section{Conclusion}

We presented \ourChap, an agentic pipeline for corporate bond pricing that
combines confidence-based routing from direct observations to
progressively broader comparable-bond cohorts with agent-selected
lookback windows, structured numerical reasoning, and online error
correction. Across six biweekly TRACE evaluation periods from February to
May 2026, \ourChap{} generally outperforms LightGBM,
Chronos-2, a CoT-LLM, and Last Trade. Relative to Chronos-2 and the same-backbone CoT-LLM,
the largest gains occur for the least-liquid bonds; relative to LightGBM, the
improvement is larger in the volatile evaluation period; and relative to Last Trade, \ourChap{} has higher
prediction coverage, especially for the least-liquid bonds. Similar results with Claude
Opus~4.6 and GPT-5.5 suggest that the gains are not specific to a
single LLM backbone. The results suggest particular value for illiquid bonds
with limited direct trading history and during changing market conditions.
Each prediction includes its selected evidence, numerical intermediates,
adjustments, and free-text rationale, providing a structured record that
facilitates post-hoc inspection and human oversight in fixed-income workflows.

\bibliographystyle{ACM-Reference-Format}
\bibliography{references}

@article{ansari2025chronos2,
  title={Chronos-2: From Univariate to Universal Forecasting},
  author={Ansari, Abdul Fatir and Shchur, Oleksandr and K{\"u}ken, Jaris and Auer, Andreas and Han, Boran and Mercado, Pedro and Bohlke-Schneider, Michael and Wang, Yuyang and Karypis, George and others},
  journal={arXiv preprint arXiv:2510.15821},
  year={2025}
}

@article{bao2011illiquidity,
  title={The illiquidity of corporate bonds},
  author={Bao, Jack and Pan, Jun and Wang, Jiang},
  journal={The Journal of Finance},
  volume={66},
  number={3},
  year={2011}
}

@article{goldstein2007liquidity,
  title={Transparency and Liquidity: A Controlled Experiment on Corporate Bonds},
  author={Goldstein, Michael A and Hotchkiss, Edith S and Sirri, Erik R},
  journal={Review of Financial Studies},
  volume={20},
  number={2},
  year={2007}
}

@misc{anthropic2025claude,
  title={Claude models},
  author={{Anthropic}},
  year={2025},
  howpublished={\url{https://docs.anthropic.com/en/docs/about-claude/models}},
  note={Accessed June 2026}
}

@misc{openai2025gpt,
  title={{GPT}-5.5},
  author={{OpenAI}},
  year={2025},
  howpublished={\url{https://openai.com/index/introducing-gpt-5-5/}},
  note={Accessed June 2026}
}

@misc{finra2002trace,
  title={{TRACE}: Trade Reporting and Compliance Engine},
  author={{FINRA}},
  year={2002},
  howpublished={\url{https://www.finra.org/filing-reporting/trace}}
}

@misc{sifma2026corpbonds,
  title={{US} Corporate Bonds Statistics},
  author={{SIFMA}},
  year={2026},
  howpublished={\url{https://www.sifma.org/research/statistics/us-corporate-bonds-statistics}},
  note={Q1 2026 data. Accessed: 2026-06-29}
}

@article{alonso2026pretrainedtimeseriesfoundationmodels,
  title={Pretrained Time-Series Foundation Models for Financial Return Forecasting},
  author={Noguer i Alonso, Miquel and Pereira Franklin, Rodolfo},
  journal={arXiv preprint arXiv:2606.27100},
  year={2026}
}

@article{rahimikia2025revisiting,
  author={Rahimikia, Eghbal and Ni, Hao and Wang, Weiguan},
  title={Re(Visiting) Time Series Foundation Models in Finance},
  journal={arXiv preprint arXiv:2511.18578},
  year={2025}
}

@inproceedings{zhou2022temporal,
  author={Zhou, Dan and Uddin, Ajim and Tao, Xinyuan and Shang, Zuofeng and Yu, Dantong},
  title={Temporal Bipartite Graph Neural Networks for Bond Prediction},
  booktitle={Proc. ACM ICAIF},
  year={2022}
}

@inproceedings{rosaler2024enhanced,
  author={Rosaler, Joshua and Desai, Dhruv and Sarmah, Bhaskarjit and Vamvourellis, Dimitrios and Onay, Deran and Pasquali, Stefano and Mehta, Dhagash},
  title={Enhanced Local Explainability and Trust Scores with Random Forest Proximities},
  booktitle={Proc. ACM ICAIF},
  year={2024}
}

@inproceedings{preetha2024machine,
  author={Saha, Preetha and Lyu, Jasmine and Desai, Dhruv and Chauhan, Rishab and Jeyapaulraj, Jerinsh and Chu, Peter and Sommer, Philip and Mehta, Dhagash},
  title={Machine Learning-based Relative Valuation of Municipal Bonds},
  booktitle={Proc. ACM ICAIF},
  year={2024}
}

@inproceedings{jeyapaulraj2022supervised,
  author={Jeyapaulraj, Jerinsh and Desai, Dhruv and Mehta, Dhagash and Chu, Peter and Pasquali, Stefano and Sommer, Philip},
  title={Supervised similarity learning for corporate bonds using Random Forest proximities},
  booktitle={Proc. ACM ICAIF},
  year={2022}
}

@inproceedings{saha2025large,
  author={Saha, Preetha and Lyu, Jingrao and Saxena, Arnav and Zhao, Tianjiao and Mehta, Dhagash},
  title={Large Language Model Agents for Investment Management: Foundations, Benchmarks, and Research Frontiers},
  booktitle={Proc. ACM ICAIF},
  year={2025}
}

@article{xiao2024trading,
  author={Xiao, Yijia and Sun, Edward and Luo, Di and Wang, Wei},
  title={TradingAgents: Multi-Agents {LLM} Financial Trading Framework},
  journal={arXiv preprint arXiv:2412.20138},
  year={2024}
}

@article{ding2025delphyne,
  author={Ding, Xueying and Mittal, Aakriti and Gopal, Achintya},
  title={{DELPHYNE:} {A} Pre-Trained Model for General and Financial Time Series},
  journal={arXiv preprint arXiv:2506.06288},
  year={2025}
}

@inproceedings{zhang2024multimodal,
  author={Zhang, Wentao and Zhao, Lingxuan and Xia, Haochong and Sun, Shuo and Sun, Jiaze and Qin, Molei and Li, Xinyi and Zhao, Yuqing and Zhao, Yilei and Cai, Xinyu and Zheng, Longtao and Wang, Xinrun and An, Bo},
  title={A Multimodal Foundation Agent for Financial Trading: Tool-Augmented, Diversified, and Generalist},
  booktitle={Proc. ACM SIGKDD},
  year={2024}
}

@inproceedings{yu2024finmem,
  author={Yu, Yangyang and Li, Haohang and Chen, Zhi and Jiang, Yuechen and Li, Yang and Zhang, Denghui and Liu, Rong and Suchow, Jordan W. and Khashanah, Khaldoun},
  title={FinMem: {A} Performance-Enhanced {LLM} Trading Agent with Layered Memory and Character Design},
  booktitle={AAAI Spring Symposium},
  year={2024}
}

@inproceedings{li2026canllm,
  author={Li, Weixian Waylon and Kim, Hyeonjun and Cucuringu, Mihai and Ma, Tiejun},
  title={Can {LLM}-based Financial Investing Strategies Outperform the Market in Long Run?},
  booktitle={Proc. ACM SIGKDD},
  year={2026}
}

@article{das2026nexus,
  author={Das, Sarkar Snigdha Sarathi and Goyal, Palash and Parmar, Mihir and Peng, Nanyun and Tirumalashetty, Vishy and Li, Chun{-}Liang and Zhang, Rui and Yoon, Jinsung and Pfister, Tomas},
  title={Nexus : An Agentic Framework for Time Series Forecasting},
  journal={arXiv preprint arXiv:2605.14389},
  year={2026}
}

@inproceedings{li2025rdagent,
  author={Li, Yuante and Yang, Xu and Yang, Xiao and Wang, Xisen and Liu, Weiqing and Bian, Jiang},
  title={R{\&}D-Agent-Quant: {A} Multi-Agent Framework for Data-Centric Factors and Model Joint Optimization},
  booktitle={NeurIPS},
  year={2025}
}

@inproceedings{liu-etal-2026-cognitive-alpha,
  title={Cognitive Alpha Mining via {LLM}-Driven Code-Based Evolution},
  author={Liu, Fengyuan and Huang, Yi and Luo, Sichun and Wang, Yuqi and Yang, Yazheng and Li, Xinye and Hu, Zefa and Feng, Junlan and Liu, Qi},
  booktitle={Proc. ACL},
  year={2026}
}

@article{han2026quantaalpha,
  title={QuantaAlpha: An Evolutionary Framework for LLM-Driven Alpha Mining},
  author={Han, Jun and Zhang, Shuo and Li, Wei and Dong, Yifan and Hu, Tu and Zhu, Yumo and Yu, Xiaomin and Guo, Xin and Liu, Zhaowei and Wang, Kunyi and Liu, Jingping and Jiang, Tianyi and An, Ruichuan and Hu, Sen and Yang, Zhi and Che, Ronghao and Wang, Huacan},
  journal={arXiv preprint arXiv:2602.07085},
  year={2026}
}

@inproceedings{li2025timetravel,
  author={Li, Changlun and Shi, Yao and Wang, Chen and Duan, Qiqi and Ruan, Runke and Huang, Weijie and Long, Haonan and Huang, Lijun and Tang, Nan and Luo, Yuyu},
  title={Time Travel is Cheating: Going Live with DeepFund for Real-Time Fund Investment Benchmarking},
  booktitle={NeurIPS},
  year={2025}
}

@inproceedings{li2023large,
  author={Li, Yinheng and Wang, Shaofei and Ding, Han and Chen, Hang},
  title={Large Language Models in Finance: A Survey},
  booktitle={Proc. ACM ICAIF},
  year={2023}
}

@inproceedings{dong-etal-2025-large,
  title={Large Language Model Agents in Finance: A Survey Bridging Research, Practice, and Real-World Deployment},
  author={Dong, Yifei and Wu, Fengyi and Zhang, Kunlin and Dai, Yilong and Zhang, Sanjian and Ye, Wanghao and Chen, Sihan and Cheng, Zhi-Qi},
  booktitle={Findings of EMNLP},
  year={2025}
}

@article{ansari2024chronos,
  author={Ansari, Abdul Fatir and Stella, Lorenzo and T{\"{u}}rkmen, Ali Caner and Zhang, Xiyuan and Mercado, Pedro and Shen, Huibin and Shchur, Oleksandr and Rangapuram, Syama Sundar and Pineda{-}Arango, Sebastian and Kapoor, Shubham and Zschiegner, Jasper and Maddix, Danielle C. and Wang, Hao and Mahoney, Michael W. and Torkkola, Kari and Wilson, Andrew Gordon and Bohlke{-}Schneider, Michael and Wang, Bernie},
  title={Chronos: Learning the Language of Time Series},
  journal={Trans. Mach. Learn. Res.},
  year={2024}
}

@inproceedings{das2024decoder,
  author={Das, Abhimanyu and Kong, Weihao and Sen, Rajat and Zhou, Yichen},
  title={A decoder-only foundation model for time-series forecasting},
  booktitle={Proc. ICML},
  year={2024}
}

@inproceedings{woo2024unified,
  author={Woo, Gerald and Liu, Chenghao and Kumar, Akshat and Xiong, Caiming and Savarese, Silvio and Sahoo, Doyen},
  title={Unified training of universal time series forecasting transformers},
  booktitle={Proc. ICML},
  year={2024}
}

@inproceedings{zhou-etal-2025-merit,
    title = "{MERIT}: Multi-Agent Collaboration for Unsupervised Time Series Representation Learning",
    author = "Zhou, Shu  and
      Xuan, Yunyang  and
      Ao, Yuxuan  and
      Wang, Xin  and
      Fan, Tao  and
      Wang, Hao",
    booktitle = "Findings of ACL 2025",
    year = {2025},
}

@article{min2023,
    title={{FActScore}: Fine-grained Atomic Evaluation of Factual Precision in Long Form Text Generation},
    author={Min, Sewon and Krishna, Kalpesh and Lyu, Xinxi and Lewis, Mike and Yih, Wen-tau and Koh, Pang Wei and Iyyer, Mohit and Zettlemoyer, Luke and Hajishirzi, Hannaneh},
    journal={arXiv preprint arXiv:2305.14251},
    year={2023}
  }

@online{anthropic2025structuredoutputs,
  author  = {{Anthropic}},
  title   = {Structured Outputs},
  year    = {2025},
  url     = {https://platform.claude.com/docs/en/build-with-claude/structured-outputs},
  urldate = {2026-07-30}
}

@article{bianchi2021bond,
  title={Bond Risk Premia with Machine Learning},
  author={Bianchi, Daniele and B{\"u}chner, Matthias and Tamoni, Andrea},
  journal={The Review of Financial Studies},
  volume={34},
  number={2},
  pages={1046--1089},
  year={2021}
}

\end{document}